\documentclass[]{spie}  

\usepackage{amsmath,amsfonts,amssymb}
\usepackage{graphicx}
\usepackage[colorlinks=true, allcolors=blue]{hyperref}
\usepackage[absolute,overlay]{textpos}
\usepackage{xcolor}

\title{A Natural Language Interface for Urban 3DGS Scene Representations Using Large Language Models}

\author[]{Benjamin Kahl}
\author[]{Marcus Hebel}
\author[]{Michael Arens}
\affil[]{Fraunhofer IOSB, Ettlingen, Fraunhofer Institute of Optronics, System Technologies and Image Exploitation. Fraunhofer Center for Machine Learning.\\Gutleuthausstr. 1, 76275 Ettlingen, Germany}

\authorinfo{Further author information:\\Benjamin Kahl: benjamin.kahl@iosb.fraunhofer.de, phone: +49 7243 992-393, ORCID: 0009-0009-3423-2823\\ Marcus Hebel: marcus.hebel@iosb.fraunhofer.de, phone: +49 7243 992-323, ORCID: 0000-0003-4301-7286\\ Michael Arens: michael.arens@iosb.fraunhofer.de, phone: +49 7243 992-147, ORCID: 0000-0002-7857-0332}

\begin{document} 

\begin{textblock*}{17.5cm}(2cm, 0.3cm) 
    \noindent
    \small \textcolor{gray}{\fontfamily{qcr}\selectfont This is an author-prepared version. The original publication can be found in the SPIE Digital Library: Benjamin Kahl, Marcus Hebel, and Michael Arens "A Natural Language Interface for Urban 3DGS Scene Representations Using Large Language Models", Proc. SPIE 14290, Artificial Intelligence for Security and Defence Applications IV, 1429013 (12 Nov 2026); https://doi.org/10.1117/12.3116582
    Systematic reproduction and distribution, duplication of any material in this paper for a fee or for commercial purposes, or modification of the content of the paper are prohibited.}
\end{textblock*}

\maketitle
\thispagestyle{empty} 

\begin{abstract}
While 3D Gaussian Splatting (3DGS) has significantly advanced 3D urban reconstruction, raw splat representations lack object-level semantic awareness. This paper presents a model-agnostic natural language interface that enables intuitive, conversational interaction with urban 3DGS environments through Large Language Model (LLM) agents. The proposed pipeline decomposes urban scenes into discrete entities via top-down segmentation and annotates each entity with vision-language descriptions and vector embeddings for semantic search. Our agent uses a provider-agnostic backend capable of running entirely offline on consumer-grade hardware, relying on a text-only dynamic view context to maintain a manageable LLM context window. The system supports real-time per-entity modifications, including visibility toggling and color adjustments, while preserving high frame rates. We demonstrate the system's capabilities across four diverse urban scenes, highlighting its potential for enhancing situational awareness and decision-making in complex 3D environments.
\end{abstract}


\section{INTRODUCTION}
\label{sec:intro}

\begin{figure*}[t]
  \centering
  \includegraphics[width=\linewidth]{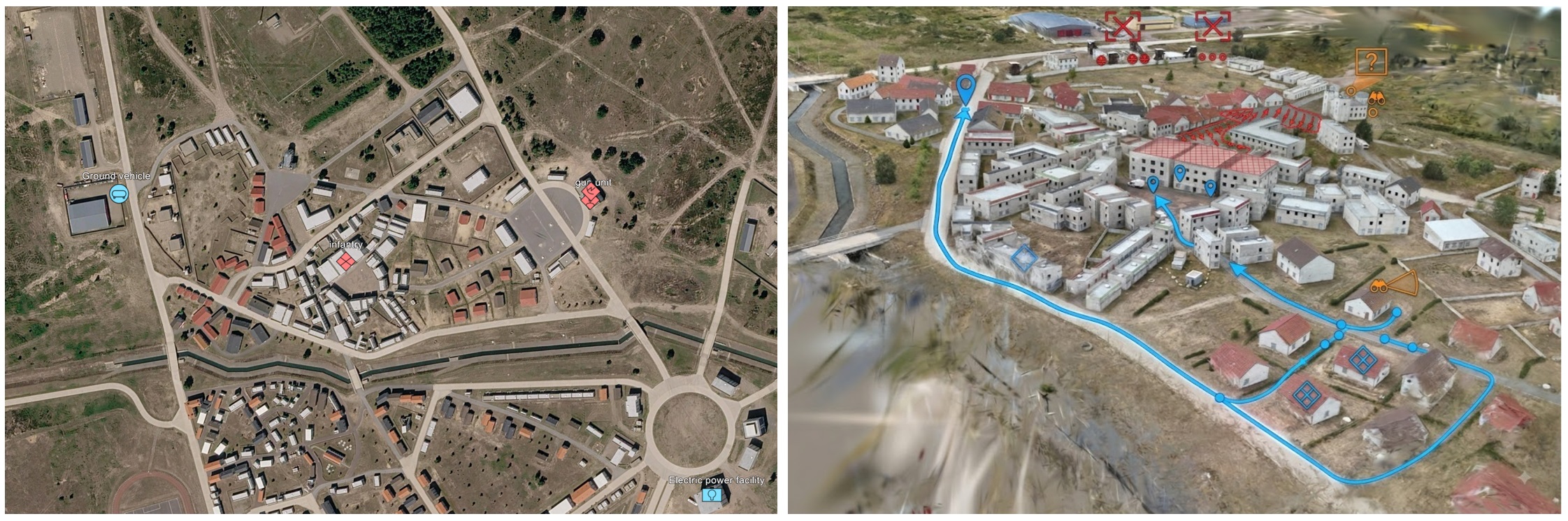}
  \caption{Screenshot from the popular geospatial situational-awareness software WinTAK\cite{Wintak, usbeck2015_atak} (left), and conceptual markings and annotations on an equivalent 3D Gaussian Splatting scene (right).}
  \label{fig:2d_v_3d_concept}
\end{figure*}

Contemporary urban mapping and situational-awareness systems continue to rely heavily on 2D satellite imagery and maps, despite the increasing availability of 3D sensor data\cite{usbeck2015_atak, kahl2025_3drep}. While 2D representations are easy to interpret, they often fail to capture the full complexity of urban environments, particularly vertical structures, occlusions, and multi-level layouts, impeding tasks such as route planning and visibility estimation\cite{kahl2025_3drep, auer2018_3dlos} (see Fig.~\ref{fig:2d_v_3d_concept}).

The advent of modern, differentiable rendering techniques such as 3D Gaussian Splatting (3DGS)\cite{kerbl2023_3dgs} and Neural Radiance Fields (NeRFs)\cite{mildenhall2020_nerf} has made it possible to automatically fuse multi-modal sensor inputs, including aerial imagery and LiDAR, into a single, coherent and often highly realistic 3D scene\cite{haitz2024_aerial, jiang2025_ligs}.

Interactions beyond the initial scene reconstruction and visualization, however, remain a challenge. A trained splat reproduces the appearance of a scene faithfully, but carries no notion of the objects within it. Even once discrete objects are recovered, their meta-data, semantic labels and descriptions cannot all be adequately visualized in a single render or overview, and presenting everything at once impairs rather than aids operator performance\cite{dadashi2017_overload}. Reaching the relevant information through a conventional GUI or command syntax requires the operator to know beforehand what to look for and how the system names it, which can be cumbersome for non-specialists.

Meanwhile, large language models (LLMs) have emerged as a powerful tool for bridging natural-language requests to complex operations\cite{wang2024_agentsurvey}. Coupled with tools and a reasoning loop\cite{yao2023_react, schick2023_toolformer}, they can retrieve relevant data and act on it, all while letting the user express their intent in their own words rather than in a formal command syntax. This capability motivates our approach: we propose a natural-language interface that allows users to interact with complex 3D scenes in the same manner, by querying, manipulating, and exploring the scene through an LLM-powered agent.

Concretely, our contributions are fourfold: (i) an automated pipeline that segments an urban 3DGS scene into discrete instances and annotates them with LLM-readable descriptions, (ii) a text-only dynamic view-context (DVC) mechanism which keeps the LLM's context window manageable while enabling compatibility with small, local and single-modality LLMs, (iii) an efficient integration of per-entity operations into the 3DGS rendering pipeline\cite{kerbl2023_3dgs} leveraging GPU parallelization for real-time changes, and (iv) a provider- and model-agnostic design that can run entirely locally and offline on consumer hardware\cite{caballero2025_natsec}.

\subsection{Related Work}

Recent advances have demonstrated that LLMs equipped with external tools and an internal reasoning loop\cite{yao2023_react, schick2023_toolformer, wang2024_agentsurvey} can translate informal, natural-language requests into a sequence of concrete, actionable calls. Using this concept to enable a natural-language interface to 3D scene representations has been explored in a variety of contexts. Among these are robot task planning over 3D scene graphs\cite{rana2023_sayplan, gu2024_conceptgraphs}, geospatial analysis workflows\cite{li2023_llmgeo, zhang2024_geogpt}, and volume visualization over an editable 3DGS scene\cite{ai2026_nli4volvis}.

These systems often either build directly on or are closely related to previous work that has sought to augment neural representations with semantics. LERF\cite{kerr2023_lerf}, for instance, embeds CLIP\cite{radford2021_clip} features in a radiance field. LangSplat\cite{qin2024_langsplat} and Feature-3DGS\cite{zhou2024_feature3dgs} distill language and foundation-model features into Gaussians, while Semantic Gaussians\cite{guo2024_semanticgaussians} and OpenGaussian\cite{wu2024_opengaussian} push open-vocabulary understanding towards the level of individual points.

Other lines of research have explored language-driven editing of neural scene representations. Instruct-NeRF2NeRF\cite{haque2023_instructn2n} propagates a text-conditioned image edit through a NeRF, GaussianEditor\cite{chen2024_gaussianeditor} and Gaussian Grouping \cite{ye2024_gaussiangrouping} perform comparable operations directly on 3DGS primitives.

Most of these systems operate on small, indoors or object-centric captures and work directly on the primitives of a neural representation.
In contrast, our endeavours adopt a coarser granularity so they may be applied to large-scale urban scenes. Rather than annotating or working directly with primitives, we segment an urban scene once into discrete entities and expose each as a first-class object with an identifier, geometry and a textual description, much as a game engine treats the contents of a scene.

\section{BACKGROUND}
\label{sec:background}

Both 3D Gaussian Splatting and Large Language Models are products of modern deep learning, yet they address fundamentally different problems. While 3DGS reconstructs and renders a three-dimensional world, LLMs reason over and generate natural language. As a basis for the subsequent sections, we briefly summarize the concepts of each that are relevant to this work.

\subsection{3D Gaussian Splatting}

3D Gaussian Splatting (3DGS)\cite{kerbl2023_3dgs} is the most recent and, at present, most widely adopted member of a family of self-learned 3D scene representations. Similarly to Neural Radiance Fields (NeRFs)\cite{mildenhall2020_nerf} and Instant-NGPs\cite{mueller2022_instantngp}, it leverages the principle of \textit{differentiable rendering}, generating an image from a set of parameters through a combination of differentiable operations, so that those parameters can be optimized by gradient descent. Rather than encoding the scene implicitly in the weights of a neural network, 3DGS represents it as a large set of explicit primitives called \textit{Gaussians}. A Gaussian $G_i$ at position $\boldsymbol{\mu}_i$ with covariance matrix $\Sigma_i$ is given by

\begin{equation}
  G_i(\mathbf{p}) = \exp\left(-\frac{1}{2}(\mathbf{p} - \boldsymbol{\mu}_i)^\top \Sigma_i^{-1} (\mathbf{p} - \boldsymbol{\mu}_i)\right),
  \label{eq:gaussian}
\end{equation}

where $\Sigma_i$ encodes an anisotropic orientation and scale. Each primitive additionally carries an opacity and a color, with optional spherical-harmonic coefficients that model view-dependent appearance.

\begin{figure*}[h]
  \centering
  \includegraphics[width=\linewidth]{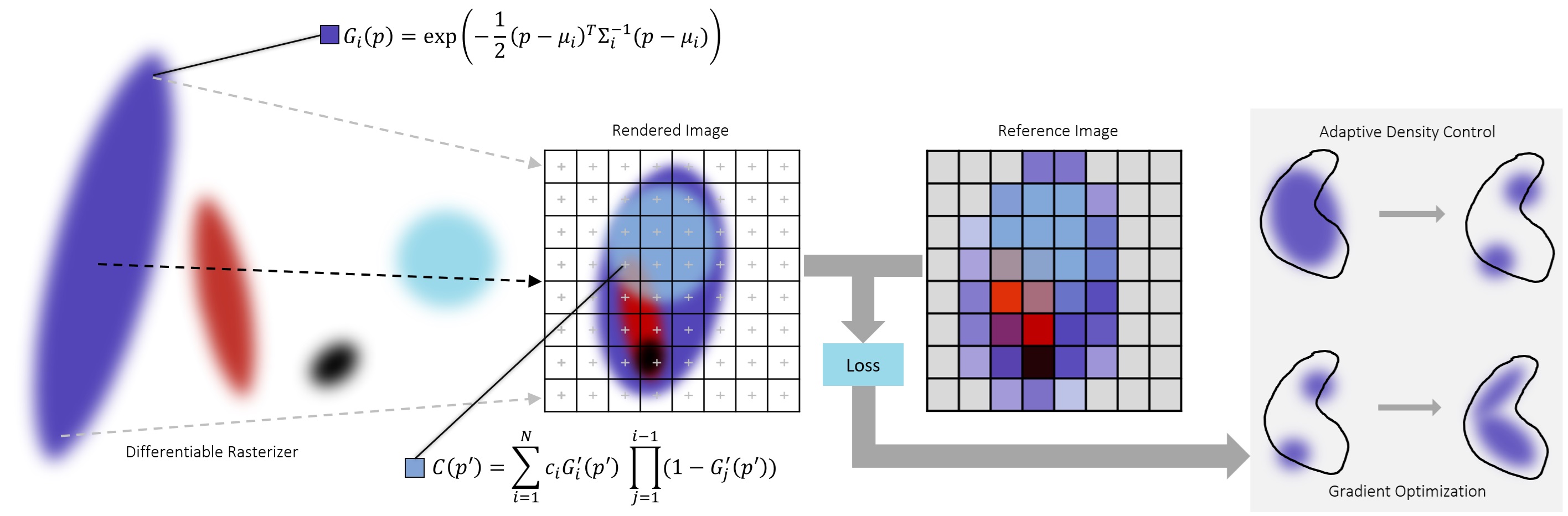}
  \caption{Illustration of the training process of a 3D Gaussian Splatting scene, as depicted by Kahl et. al\cite{kahl2025_3drep}. The volume-rendering of Gaussians can be reduced to a single, differentiable equation which allows the parameters of the Gaussians to be optimized by gradient descent. Adaptive Density Control (ADC) is used to adjust the number and distribution of Gaussians to match local scene detail.}
  \label{fig:gaussian_splat_super}
\end{figure*}

To render a view, the Gaussians are projected onto the virtual image plane and rasterized (ie. \textit{splatted}). Unlike with NeRFs, this requires neither ray-marching nor repeated sampling. Instead, the primitives are sorted back-to-front and composited with a simple alpha blend given by:

\begin{equation}
  C(\mathbf{p}') = \sum_{i=1}^{N} c_i G'_i(\mathbf{p}') \prod_{j=1}^{i-1}\left(1 - G'_j(\mathbf{p}')\right).
  \label{eq:alphablend}
\end{equation}

Where $\mathbf{p}'$ is the target pixel, covered by $N$ depth-sorted Gaussians with colors $c_i$ and 2D projections $G'_i$.

Both the projection and the blend are differentiable, thus a loss between the rendered image and a reference photograph can be formed and back-propagated into the Gaussians themselves, nudging them to reproduce the original sensor data more faithfully. If this process is repeated across several viewpoints, the Gaussians converge on a single representation that accommodates them all. Adjustments on the number of Gaussians are made periodically through \textit{Adaptive Density Control}, which clones, splits, and prunes Gaussians to match local scene detail (see Fig.~\ref{fig:gaussian_splat_super}).

This approach has proven remarkably successful, thanks to its photorealism (see Fig. \ref{fig:2d_v_3d_concept} right) and real-time rendering performance.
While a trained model is excellent for producing images, it is ill-suited to almost everything else. Tasks such as collision detection, visibility determination, physical simulation, or pathfinding have no natural formulation over a cloud of overlapping Gaussians, and are conventionally delegated to a derived mesh or voxel grid\cite{kahl2025_3drep}. Furthermore, correct compositing depends on a global, per-frame depth sort of all primitives, which complicates isolating, editing, or re-rendering individual objects.

\subsection{Large Language Models and Agents}

Modern language models are built on the \textit{Transformer} architecture introduced by Vaswani et al.\cite{vaswani2017_transformer}, whose attention mechanism has since been adopted in domains beyond language\cite{mildenhall2020_nerf}. At a high level, an LLM encodes tokens (words and word fragments) as high-dimensional vectors that capture both their meaning and their relationships to the surrounding context, and is trained to predict the single most probable next token given all those that precede it. Applying this prediction repeatedly produces a fluent stream of text one token at a time.

Scaled up and trained on a large corpus of text, this deceptively simple mechanism has improved to the point where natural language has become a practical new interface to computing\cite{kaplan2020_scaling, brown2020_gpt3}. Even comparatively small models that run locally are now capable of reliably interpreting instructions phrased in many different ways\cite{ouyang2022_instructgpt, gemma2026_gemma4}, along with the relationships and context those instructions carry.

The input such a model can process is nevertheless constrained by a finite \textit{context window}, and both cost and latency grow with the number of tokens placed in it. Retrieval accuracy, likewise degrades with longer inputs\cite{liu2024_lostmiddle}.

\subsubsection{Tool Calling}

Most current models are additionally trained to invoke external \textit{tools}\cite{schick2023_toolformer}. Common examples include searching the web, querying a database, or calling an application's API\cite{patil2024_gorilla}. This allows LLMs to be used as a translation layer between natural language and concrete, executable actions. The model determines which functions to call, without the user needing to know that those functions, or their exact syntax, exist.

Closely related is the notion of an \textit{embedding}: a fixed-length vector, produced by a model of the same transformer lineage, that encodes the meaning of a piece of text or an image such that semantically similar inputs map to nearby points in the vector space. Sentence transformers\cite{reimers2019_sbert} produce such vectors for text, while CLIP\cite{radford2021_clip} embeds images and text into a single shared space. Comparing embeddings by cosine similarity enables \textit{semantic search}, in which a query is matched against a corpus by meaning rather than by exact keywords.

\subsubsection{ReAct Prompting and Agents}

\begin{figure*}[h]
  \centering
  \includegraphics[width=\linewidth]{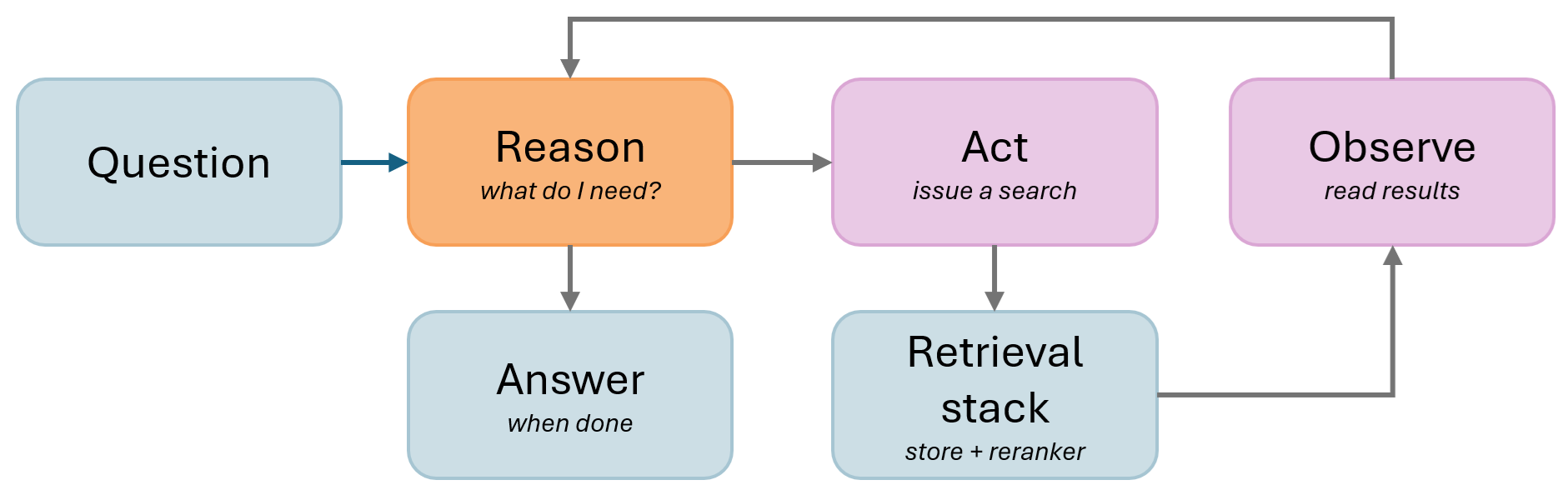}
  \caption{Diagram of the ReAct prompting loop. The model alternates between reasoning about the task and acting on the world through tools, observing the results and using them to inform its next reasoning step. Retrieval can be performed in a variety of ways, including text-search, retrieval-augmented generation (RAG)\cite{lewis_rag} etc.}
  \label{fig:react_graph}
\end{figure*}

LLMs can be prone to \textit{hallucination}\cite{ji2023_hallucination} and to compounding early mistakes over the course of a response. ReAct (\textit{Reasoning and Acting}) prompting\cite{yao2023_react} (see Fig. \ref{fig:react_graph}) mitigates this by interleaving explicit reasoning with tool use, alternating between internal \textit{thought} steps (in which it assesses the task and plans its next move) and \textit{action} steps (in which it calls a tool and observes the result).

When such a reasoning loop is combined with access to tools and some form of memory, the result is what is commonly termed an \textit{agent}\cite{wang2024_agentsurvey}.

\section{SYSTEM ARCHITECTURE}
\label{sec:architecture}

This section describes the end-to-end design of our system. The application is implemented in the Unity engine, with 3DGS scenes rendered with a modified version of the \texttt{gsplat-unity} package\cite{gsplat_unity} and all language model interactions handled by a custom-written package that communicates with both local and cloud LLM providers through a common interface.

\begin{figure*}[h]
  \centering
  \includegraphics[width=\linewidth]{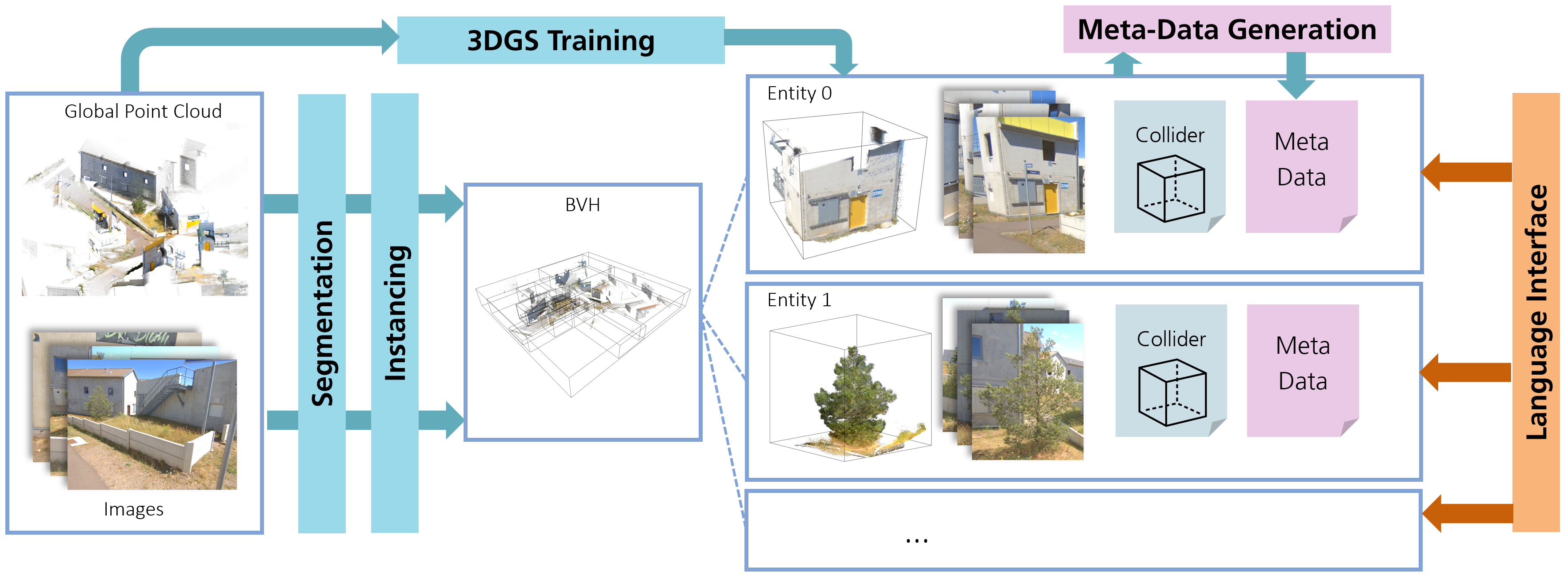}
  \caption{Overview of the system architecture. We either segment a 3DGS directly, or segment the captured LiDAR point cloud before training the 3DGS. The resulting entities are instantiated, annotated with meta-data and accessed or modified through tools called by an LLM-driven agent.}
  \label{fig:overall_architecture}
\end{figure*}

At a high level, the system can be divided into an \textit{offline preparation} stage and an \textit{online usage} stage. As illustrated in Fig.~\ref{fig:overall_architecture}, a 3DGS scene is first segmented and instanced into a set of discrete \textit{entities}. Alternatively, the scene can be segmented on a point cloud \textit{before} the corresponding 3DGS model is trained.

Once a scene has been prepared, the user interacts with it through a natural-language interface, issuing queries and commands that are interpreted by the system in real time, taking the user's current view context into account.

\subsection{Instance Segmentation}
\label{sec:seg}

Decomposing a point cloud or Gaussian-splat scene into discrete objects is an established problem, with solutions ranging from learned point-cloud networks such as PointNet\cite{qi2017_pointnet} to promptable image-segmentation models\cite{kirillov2023_sam}. Rather than adopt a general-purpose segmenter, we exploit the fact that urban scenes are largely planar in their overall layout. Projected along the vertical axis, a city block resembles a satellite or map view, in which buildings, trees, and other structures are clearly separated by roads and open ground. Much of the segmentation problem can therefore be reduced to two dimensions.

\subsubsection{Vertical Outline Segmentation}

\begin{figure*}[h]
  \centering
  \includegraphics[width=\linewidth]{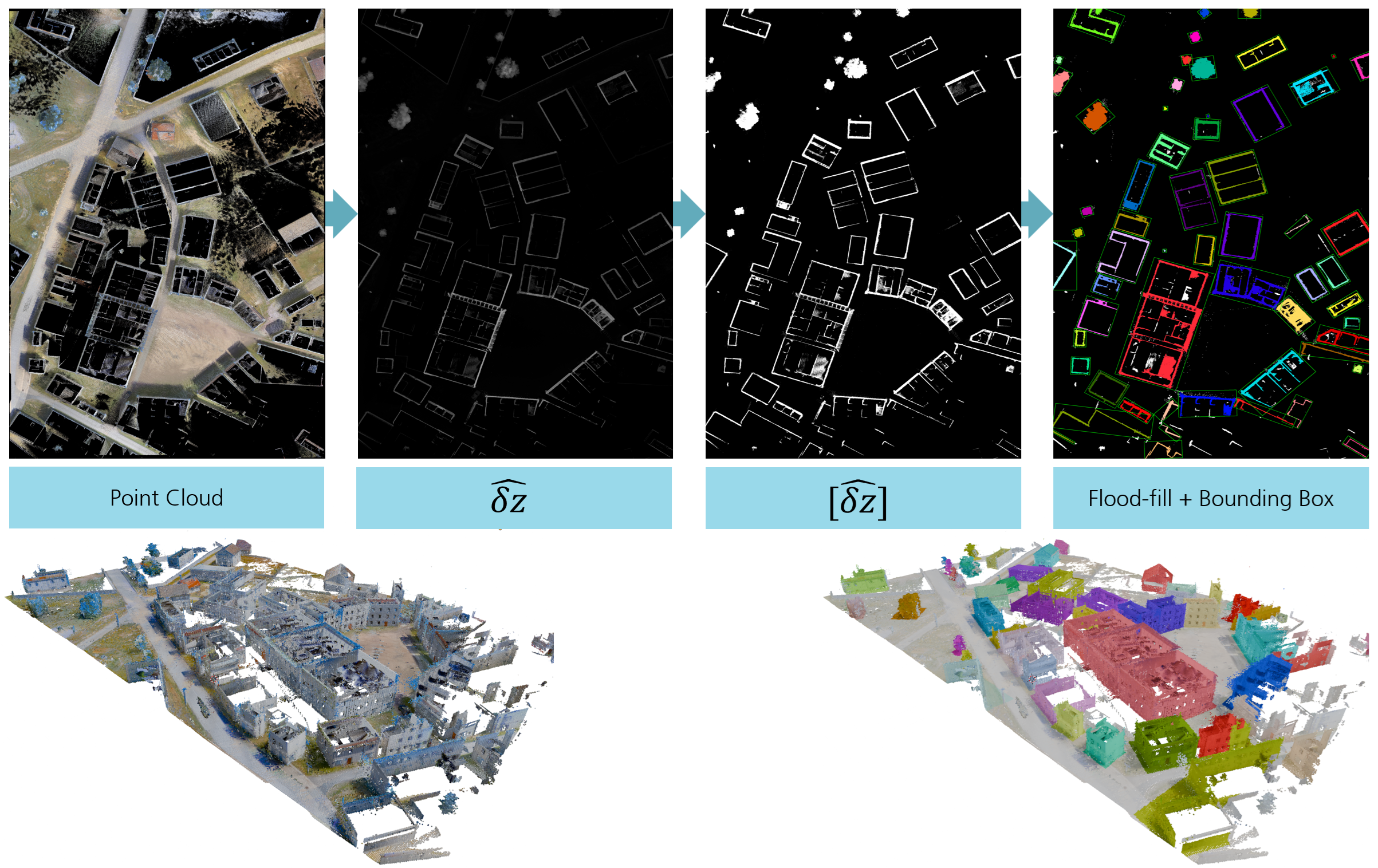}
  \caption{Vertical outline segmentation. The scene's points are projected top-down into a normalized vertical-extent map $\widehat{\delta z}$. The map is thresholded into a binary mask $[\widehat{\delta z}]$ and a flood fill followed by bounding-box fitting then yields the individual entities. Scene: Schnoeggersburg, Germany (own capture).}
  \label{fig:voseg}
\end{figure*}

In the case of point clouds we adopt a method we refer to as \textit{vertical outline segmentation}. Using an orthographic top-down projection, the scene's points are rasterized onto a 2D texture aligned with the ground plane (the resolution is chosen based on the density of the point cloud). Each pixel records the \textit{vertical extent} $\delta z = |z_{\max} - z_{\min}|$ between the highest and lowest points projecting onto it. The result, shown in Fig.~\ref{fig:voseg}, is a grayscale map in which regions of high verticality, such as building walls and trees, appear bright, while even ground remains dark.

This vertical-extent map is binarized with a threshold, separating the high-verticality outlines from the flat background. A flood fill then groups the connected components (``islands'') of the resulting mask into candidate objects, and an axis-aligned bounding box is fitted to each.

The method is appealingly simple and requires no training or learned model, but struggles with scenes where buildings are packed closely together.

\subsubsection{Learned Segmentation with SAM3}

Our second approach replaces the mathematical heuristic with a learned, semantically aware segmenter, while retaining the same top-down premise. 
Assuming an existing trained 3DGS, we capture a top-down orthophoto of it\footnote{Due to limitations in texture resolution, the capture is performed in tiles that are afterwards stitched together. During this capture the Gaussians' maximum spherical harmonics (SH) levels are set to $0$, so that each Gaussian renders with a fixed, view-independent color, preventing visible seams where tiles meet.} as well as the required data to establish a linear mapping between image pixels and world-space ground-plane.

\begin{figure*}[h]
  \centering
  \includegraphics[width=\linewidth]{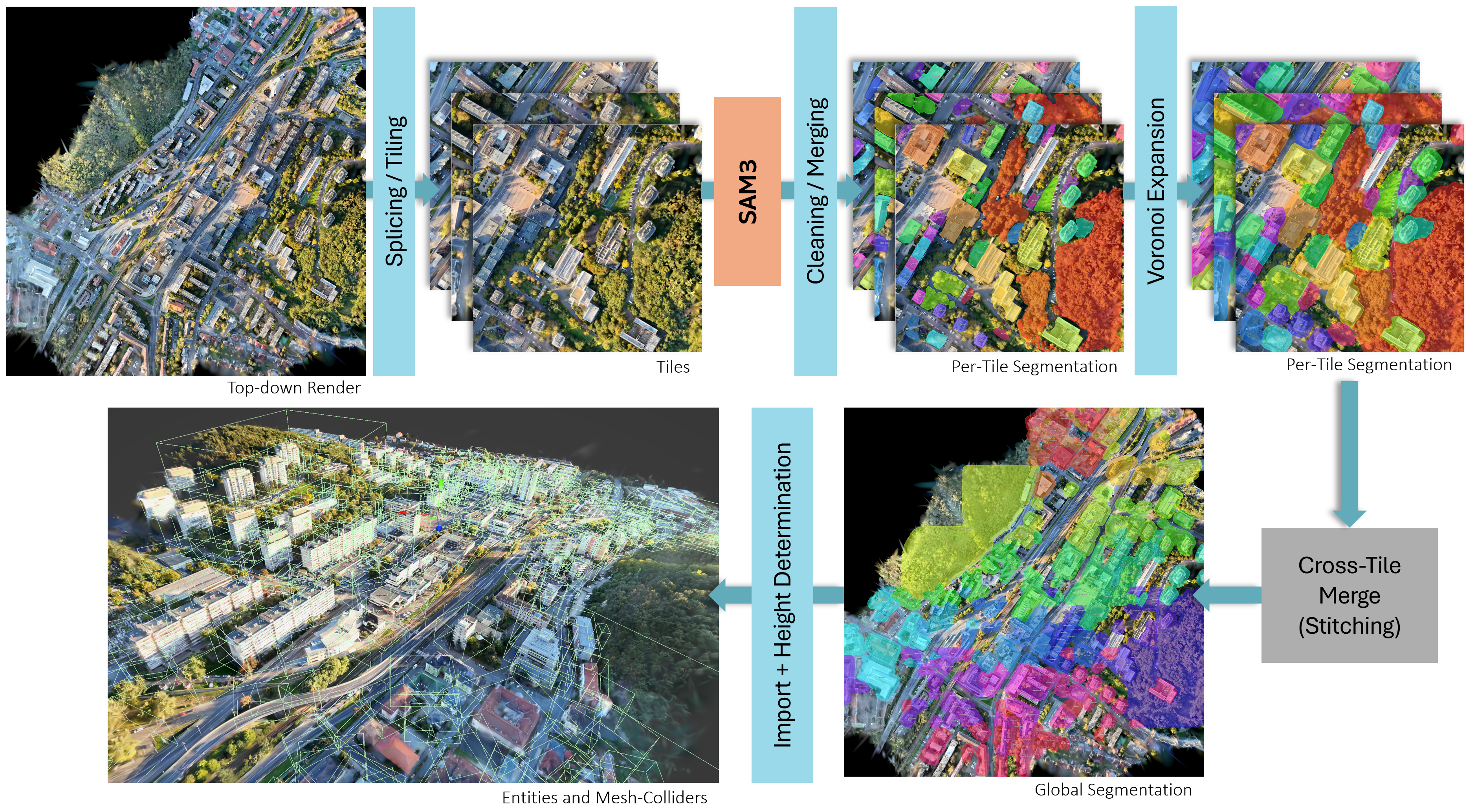}
  \caption{Segmentation pipeline. The top-down orthophoto is processed by SAM3 to produce instance masks, which are then refined, merged across tiles, and lifted onto the 3D Gaussians. Scene: Salgotarjan City Center, Hungary, by adampalvolgyi\cite{scene_salgotarjan}.}
  \label{fig:segmentation_pipeline}
\end{figure*}

As shown in Fig. \ref{fig:segmentation_pipeline}, we segment this orthophoto using the \textit{promptable concept segmentation} of SAM3\cite{carion2026_sam3}, driven by a small set of text prompts naming the entity classes of interest (e.g.\ ``building,'' ``field,'' ``forest''). Large captures are processed as overlapping tiles.

The raw masks are refined by a short cleanup pipeline that discards tiny or scattered detections, merges masks that heavily overlap or nearly contain one another and optionally fuses adjacent regions of the same area-like class. Because every tile shares the single orthographic coordinate frame, instances are then placed into global image space and merged across tile boundaries by an overlap/containment test. A final bounded Voronoi step expands each instance into nearby unassigned pixels.

\begin{figure*}[h]
  \centering
  \includegraphics[width=\linewidth]{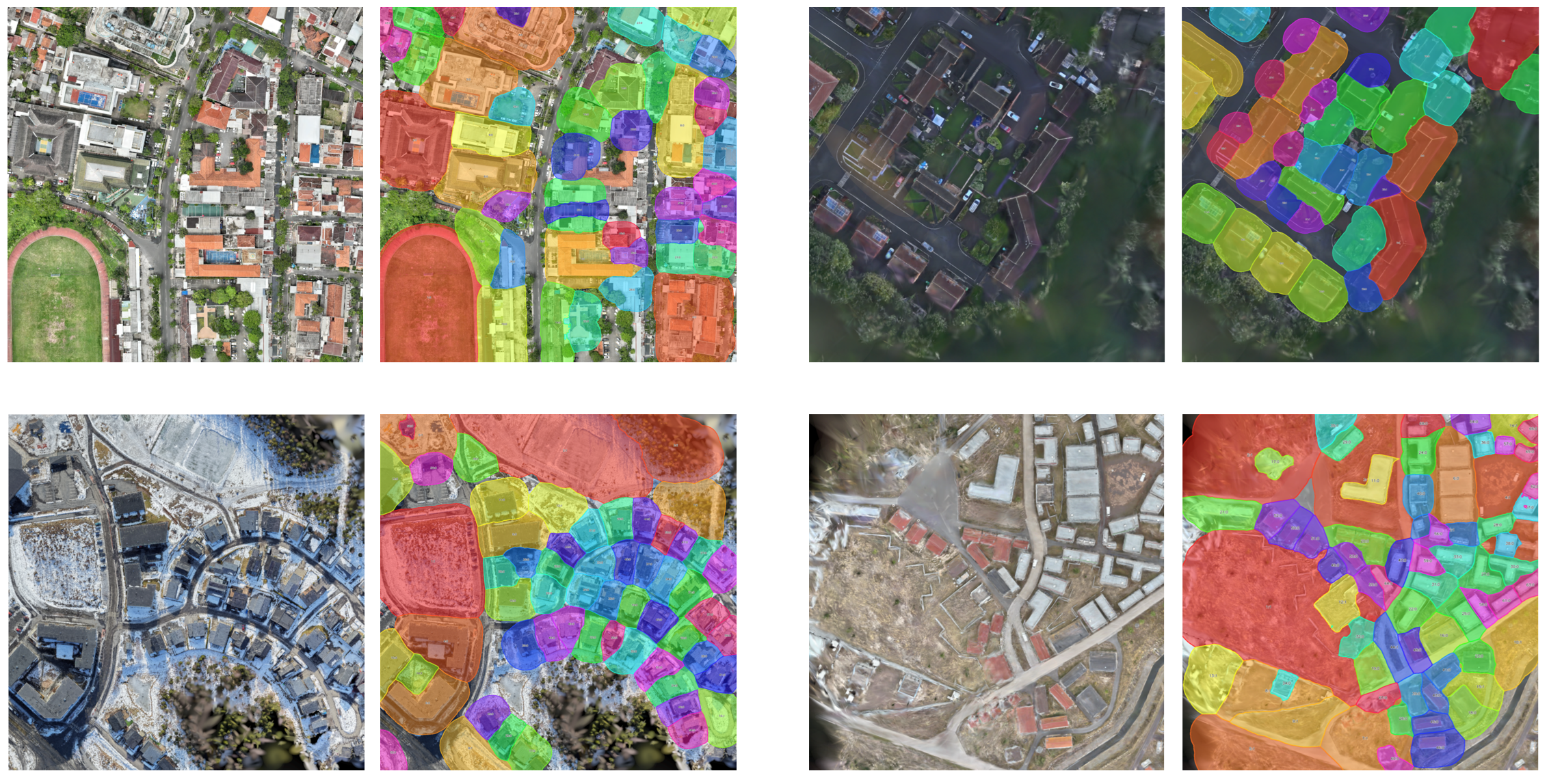}
  \caption{Our SAM3 segmentation pipeline applied to four different scenes. Top-left: Semarang, Indonesia, by kudaterbang\cite{scene_semarang}; top-right: UK Street, by lorenzo\_angeles\cite{scene_ukstreet}; bottom-left: Vuores, Finland, by jjames\cite{scene_vuores}; bottom-right: Schnoeggersburg, Germany (own capture).}
  \label{fig:segmentation_examples}
\end{figure*}

Since the pixels of this map translate linearly to world $xz$ coordinates through the stored camera, the assignment is lifted onto the splat by projecting each Gaussian's center into the map and adopting the entity found there. Compared with vertical outline segmentation, this approach separates densely packed and adjacent structures more reliably, at the cost of consistency and of occasional missed detections (see Fig. \ref{fig:segmentation_examples}). 

\subsubsection{Entity Instantiation and Collider Scaffold}
\label{sec:colliders}

Whichever of the two methods produced it, the result of segmentation is a set of 2D footprints in ground-plane coordinates together with the assignment of every Gaussian to one of them. From these footprints the entities are instantiated as objects in the Unity scene, each carrying its Gaussian membership, its metadata, and a lightweight geometric proxy.

That proxy is a \textit{box collider} derived from the entity's footprint by extruding it vertically to contain the $95$th percentile of the heights of its assigned Gaussians. Clipping at the $95$th percentile rather than the maximum gives a realistic containing height without being warped by the stray outliers common in reconstructed splats. All subsequent geometric operations, such as frustum checks, raycasts and distance measurements, are performed on this scaffold rather than on the Gaussians it contains.

\subsection{Per-Entity Metadata and Embeddings}
\label{sec:meta}

Segmentation yields a set of entities, but to make them addressable in natural language, each entity is annotated in a second offline pass with a textual description and a vector embedding.

\subsubsection{Metadata Generation}

\begin{figure*}[h]
  \centering
  \includegraphics[width=\linewidth]{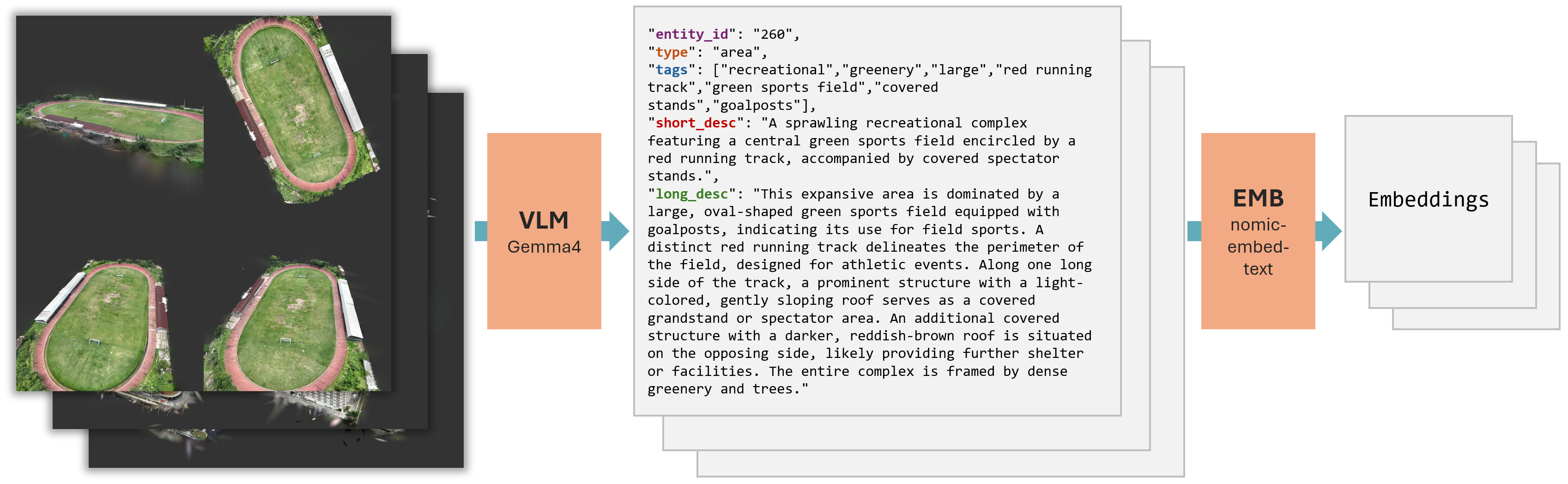}
  \caption{Overview of our metadata and embedding pipeline. Each entity is captured from four angles, the resulting collage is passed to a vision-language model to produce a textual description, and that description is embedded into a vector space for semantic search.}
  \label{fig:entity_desc_emb_pipeline}
\end{figure*}

We use a custom, virtual capture rig to first isolate (see Fig. \ref{fig:entity_desc_emb_pipeline}) each entity, then create a $2 \times 2$ collage of renders from four different angles, and pass that collage to a vision-language model to produce a textual description. We typically used a locally hosted Gemma model\cite{gemma2026_gemma4} or a cloud-served \texttt{gemini-2.5-flash}, although our provider-agnostic backend described in Section~\ref{sec:deployment} allows for a wide range of alternatives.

These descriptions form the core of the information later made available to the agent.

\subsubsection{Embeddings}

An \textit{embedding} maps a piece of text to a vector such that semantically similar inputs land near one another. During the preparation stage we embed each entity's description with \texttt{nomic-embed-text}\cite{nussbaum2024_nomicembed} and store the vector alongside it. At query time this allows the agent to search for entities based on vague descriptions through the \texttt{LOOKS\_LIKE} tool (see table~\ref{tab:tools}).

Since our scenes are overwhelmingly urban, all entity vectors tend to cluster tightly in one region of the space. To amplify their differentiation, we therefore subtract the centroid $\mathbf{c}$ of all entity embeddings from both the query and entity vectors before comparing them, like so:

\begin{equation}
  \mathbf{c} \;=\; \frac{1}{|E|} \sum_{e \in E} \mathbf{v}_e,
  \qquad
  \tilde{s}(q, e) \;=\; \cos\!\left(\mathbf{v}_q - \mathbf{c}, \; \mathbf{v}_e - \mathbf{c}\right),
\end{equation}
with $E$ being the set of all entities in the scene, $\mathbf{v}_q$ the embedding of the query and $\mathbf{v}_e$ that of entity $e$. This centering step noticeably sharpens the ranking in practice.

\subsection{3DGS Integration and Rendering}
\label{sec:rendering}

This section describes how we enable per-entity operations within the splat renderer.

\subsubsection{Rendering 3D Gaussian Splats}

Rendering a 3DGS scene typically follows one of two approaches. The one described in the original 3DGS work\cite{kerbl2023_3dgs} uses a highly optimized custom CUDA kernel that divides the screen into tiles, duplicates each Gaussian once per tile it overlaps, and obtains a depth-ordered list for every tile from a single global radix sort.

In cases where a scene only needs to be rendered and not trained, the common alternative is to convert each Gaussian into a screen-facing quad, sized and oriented by its projected 2D covariance, and to draw these through the ordinary rasterization pipeline with hardware alpha blending. While depth testing can be left to the Z-buffer, the back-to-front order of the Gaussians must still be established explicitly, typically by a GPU radix sort in view-space.

Either way, the sorting step poses a problem to our instanced 3DGS approach. If we delegate each entity to its own renderer and draw call, overlapping entities will be depth-sorted only at the granularity of their origins, leading to visual artifacts and incorrect occlusions.

\subsubsection{Per-Entity Operations}

Our renderer uses a modified version of the open-source \texttt{gsplat-unity} library\cite{gsplat_unity}, which follows the second of the above described approaches. A splat resides on the GPU not as an array of Gaussian objects but as a set of parallel structured buffers, one per property (means, covariance, scale etc.). To circumvent the above described issue, we extend this layout with one additional buffer of the same length, mapping each splat index to an entity ID. The assignment is computed once at load time from the collider scaffold of Section~\ref{sec:colliders}, by testing each Gaussian's center against the entity volumes, and thereafter persists on the GPU.

With that mapping in place, we can perform real-time, per-entity operations via \textit{compute shader} passes. A compute shader is a program executed on the GPU outside the rendering pipeline. Here, one thread is dispatched per Gaussian, reads the entity ID stored at its index, and writes to the property buffers only where that ID matches the target. Highlighting, tinting, isolating, hiding, and changes to an entity's position, color, or scale are all expressed this way.

The scene remains a single coherent splat with one depth sort and one draw call, while entity-level control is achieved by mutating the shared buffers in place, so that rendering performance stays essentially that of the unmodified renderer even for large scenes and thousands of entities.

\begin{figure*}[h]
  \centering
  \includegraphics[width=\linewidth]{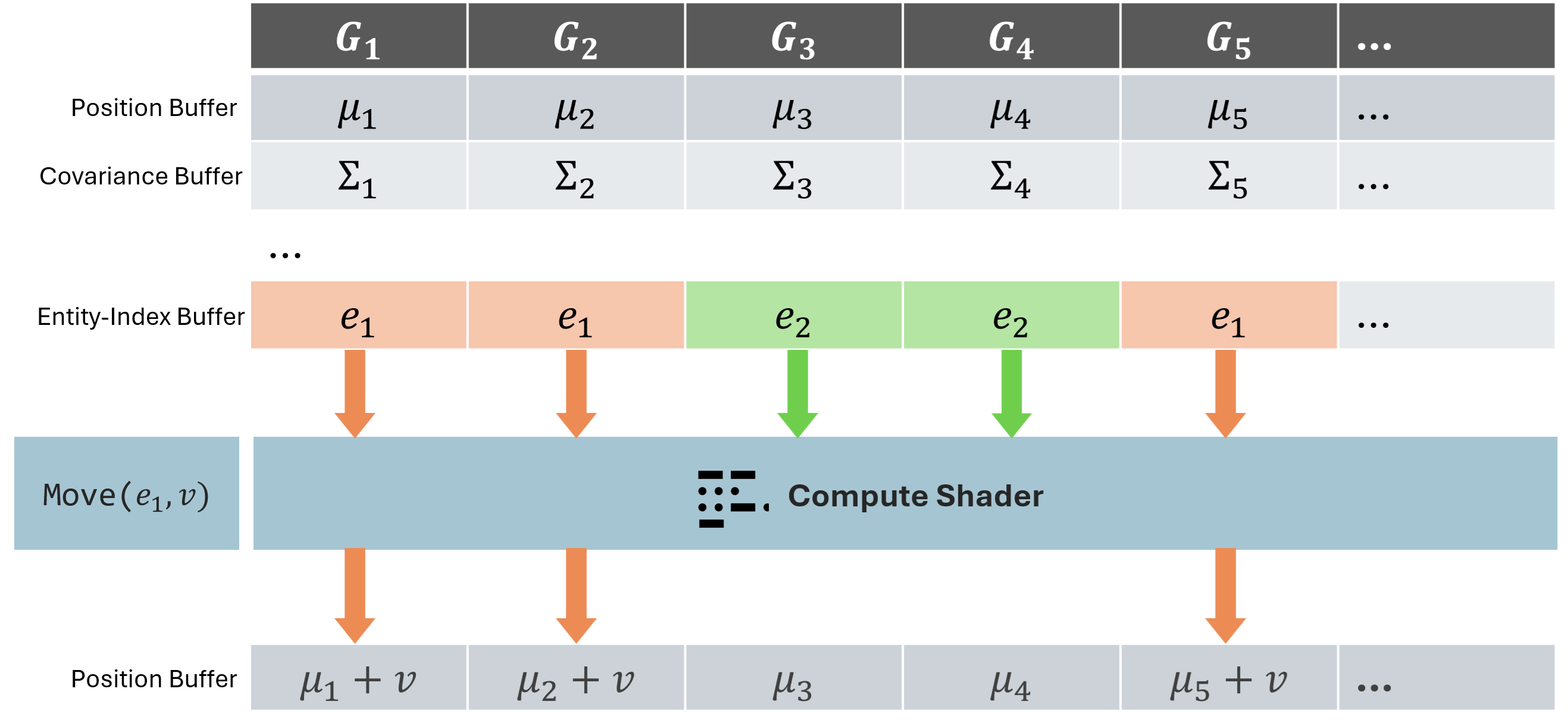}
  \caption{Per-entity rendering. An additional index buffer maps every Gaussian to an entity ID, assigned once at load time from the collider scaffold. Compute passes apply per-entity operations in place, leaving the single global depth sort and the single draw call of the splat renderer untouched.}
  \label{fig:indexbuffer}
\end{figure*}

Since these changes exist purely in GPU memory, we mirror them on the CPU side by applying the same transform to the entity's collider whenever a compute pass alters its geometry. This ensures that the geometric reasoning performed by the application, such as frustum checks, raycasts and distance measurements, continues to agree with what the user sees.

\subsection{Dynamic View Context and Agent Tools}
\label{sec:dvc}

\begin{figure*}[h]
  \centering
  \includegraphics[width=\linewidth]{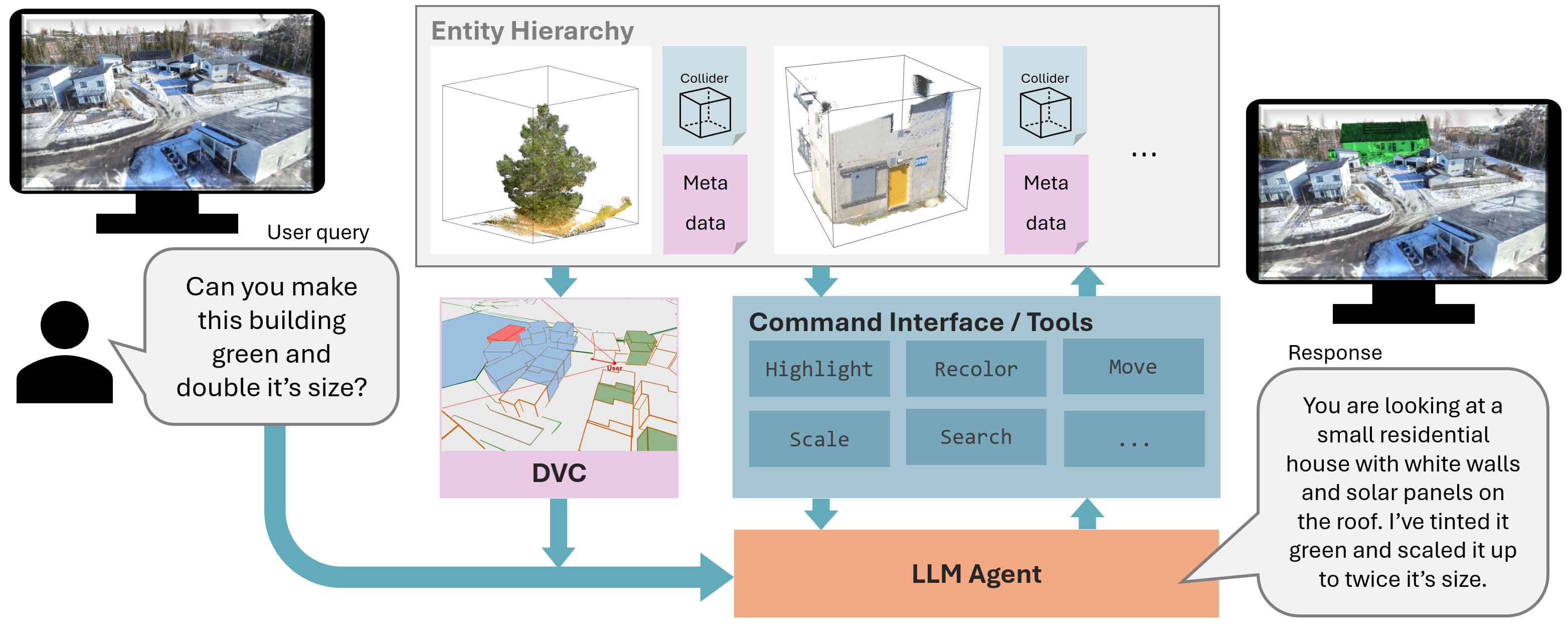}
  \caption{Runtime interaction loop. A user query is augmented with the dynamic view context (the entity the user is looking at is highlighted in red, frustum-contained entities in blue and nearby entities in green), and passed to the agent. Tool calls act on the prepared entity hierarchy, and their effects are rendered back into the user's view.}
  \label{fig:dvc_architecture}
\end{figure*}

Our agent is initialized with a configurable system prompt, assembled at runtime by the \textit{Fluid} template engine\cite{fluid}, describing the task and the tools available to it. All model access runs through a custom Unity library (HLLM, see Section~\ref{sec:deployment}), which provides embedding generation, image attachments, reasoning (``thinking'') modes, and tool calling, thus allowing us to implement a full ReAct loop\cite{yao2023_react}. The resulting runtime loop is shown in Fig.~\ref{fig:dvc_architecture}.

\subsubsection{Dynamic View Context}

Passing the metadata of an entire urban scene to the model with every message is neither feasible nor effective. Even where the context window suffices, the relevant entity is buried among hundreds of irrelevant ones. Since the user is physically situated in the scene, however, their position and orientation are a strong prior on what they are likely to be talking about. We therefore augment every query with a \textit{dynamic view context} (DVC), assembled afresh from the current camera pose.

The DVC draws on four groups of entities, in descending order of priority:
\begin{enumerate}
  \item \textbf{Landmarks.} Entities optionally flagged by the scene creator as large or operationally important, which are always included.
  \item \textbf{The focused entity.} The entity the user is currently looking at, determined by a ray cast from the screen center against the collider scaffold.
  \item \textbf{Entities in view.} All entities intersecting the camera's view frustum, prioritized by proximity.
  \item \textbf{Entities in the vicinity.} Entities within a radius of the user, whether or not they are visible, prioritized at random.
\end{enumerate}

The resulting collection is serialized to plain text and inserted alongside the query, stating explicitly which entity the user is looking at, which lie within their field of view, and which are merely nearby, so that the spatial relationship is available to the model as language rather than as coordinates. This also lets the agent resolve simple deictic phrasing such as ``this building''\cite{levinson2003_space}, without any dedicated machinery.

To further reduce the amount of information passed to the model, we redact the DVC after three messages. This prevents the context window from being filled with stale or contradictory information, while still allowing the agent to retain important findings through the \texttt{PIN\_MEMORY} tool.

\subsubsection{Agent Tools}

For this work, the agent was equipped with the toolset listed in Table~\ref{tab:tools}, which spans three kinds of action: visual emphasis, scene manipulation, and retrieval.

\begin{table}[h]
  \centering
  \caption{The agent's toolset. Entity identifiers are those assigned during segmentation and surfaced to the agent through the dynamic view context and search results.}
  \label{tab:tools}
  \begin{tabular}{ll}
    \hline
    \textbf{Tool} & \textbf{Effect} \\
    \hline
    \texttt{HIGHLIGHT(entity\_id)} & Highlight and mark the given entity. \\
    \texttt{SET\_COLOR(entity\_id, color)} & Multiplicatively tint the given entity. \\
    \texttt{ISOLATE(entity\_id)} & Hide all entities except the given one. \\
    \texttt{SHOW\_ALL()} & Reveal all previously hidden entities. \\
    \texttt{MOVE\_ENTITY(entity\_id, offset)} & Translate an entity by an offset. \\
    \texttt{SCALE\_ENTITY(entity\_id, multiplier)} & Scale an entity by a factor. \\
    \texttt{MOVE\_CAMERA\_TO(entity\_id)} & Move the user's view to look at the given entity. \\
    \texttt{PIN\_MEMORY(string)} & Record a note that survives view-context redaction. \\
    \texttt{SEARCH\_SCENE(string)} & Scene-wide substring search over all entity descriptions. \\
    \texttt{LOOKS\_LIKE(string)} & Scene-wide embedding search, ranking entities by similarity. \\
    \hline
  \end{tabular}
\end{table}

The first six act through the compute-shader path of Section~\ref{sec:rendering} and are what make the agent's answers visible in the scene rather than merely stated. \texttt{MOVE\_CAMERA\_TO} lets the agent direct the user's attention to an entity that may be behind them or out of sight. \texttt{PIN\_MEMORY} gives the agent a small persistent scratchpad, which it uses to carry findings across the redaction boundary. \texttt{SEARCH\_SCENE} and \texttt{LOOKS\_LIKE} are how the agent can look beyond the DVC whenever the answer is not among the entities described.

\subsection{Deployment and Interchangeability}
\label{sec:deployment}

HLLM abstracts model access behind a standardized JSON-based web API, so that requests are formulated independently of any particular provider or model. As a result, backends and models are interchangeable. OpenRouter\cite{openrouter} serves as the cloud backend, while Ollama\cite{ollama} serves as the local one.\footnote{A third backend based on LLamaSharp\cite{llamasharp} is also available, which requires no separate installation, but does not currently support tool calling or reasoning modes and is therefore unsuitable for the agent loop.} Switching between them is a configuration change and requires no modification to the prompts, the tool definitions, or the surrounding system.

Both halves of the application, 3DGS rendering and language-model inference, run on a single consumer-grade workstation with a modern GPU, so the complete system can operate offline with no external service in the loop. For security and defence applications, where scene data is sensitive and connectivity may be unreliable or deliberately absent, this permits deployment on air-gapped, on-premise hardware\cite{caballero2025_natsec}.

\section{DEMONSTRATION}
\label{sec:demo}

\begin{figure*}[h]
  \centering
  \includegraphics[width=\linewidth]{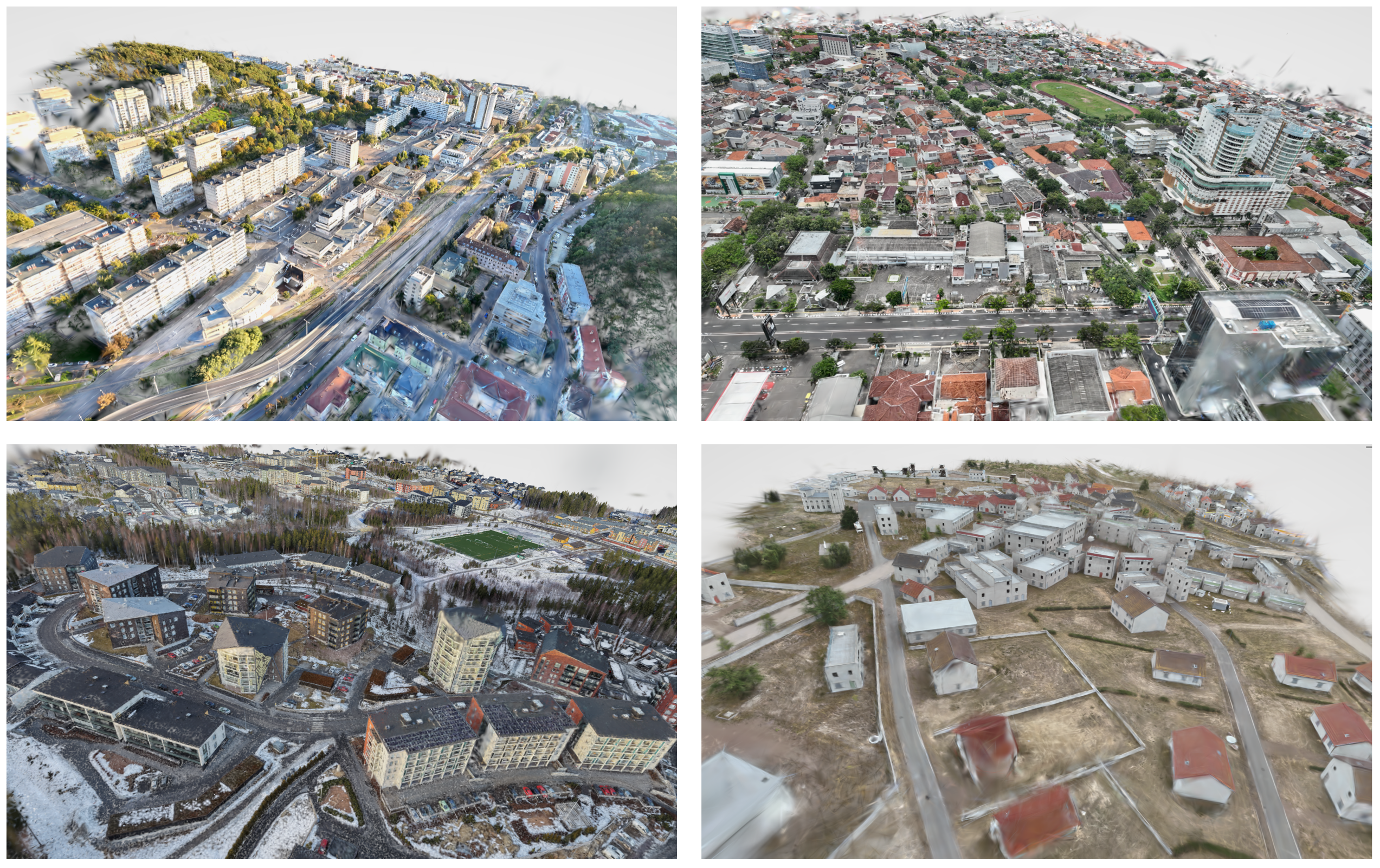}
  \caption{The four scenes used in this work. Top-left: Salgotarjan City Center, Hungary, by adampalvolgyi\cite{scene_salgotarjan}; top-right: Semarang, Indonesia, by kudaterbang\cite{scene_semarang}; bottom-left: Vuores, Finland, by jjames\cite{scene_vuores}; bottom-right: Schnoeggersburg, Germany (own capture).}
  \label{fig:testing_scenes}
\end{figure*}

We applied the pipeline to the four urban scenes shown in Fig.~\ref{fig:testing_scenes}. All four were reconstructed from drone imagery, and they differ substantially in density, layout, and reconstruction quality. Each was exercised with a range of queries and interactions, using both locally hosted and cloud-served models.

\begin{figure*}[h]
  \centering
  \includegraphics[width=\linewidth]{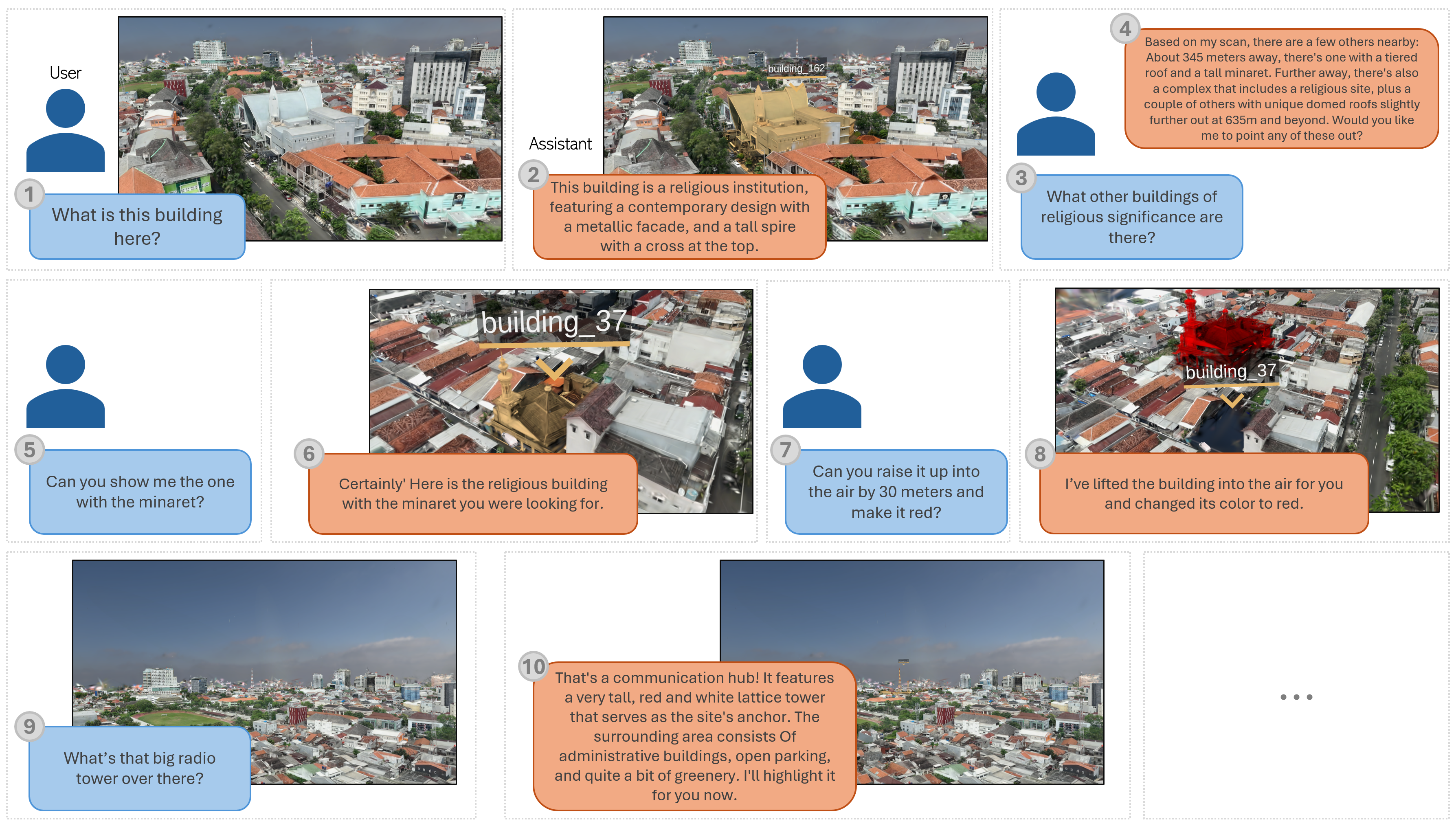}
  \caption{A multi-turn interaction in the Semarang scene\cite{scene_semarang}. The agent resolves a deictic query against the dynamic view context (1--2), searches the wider scene and reports distances (3--4), moves the user's view to a retrieved entity (5--6), applies the requested modifications (7--8), and resolves a further deictic query from the new viewpoint (9--10).}
  \label{fig:interaction_example}
\end{figure*}

The system behaved as intended, with the agent acting as a virtual guide to the scene. It answered questions such as ``What is that building over there?'' as readily as goal-directed ones like ``Where is the nearest gas station?'' or ``Where could I do sports in this city?'', and referred back to entities established earlier in the conversation. Fig.~\ref{fig:interaction_example} shows a representative multi-turn exchange, in which the agent identifies the building the user is looking at, searches the wider scene for comparable ones, moves the user's view to one of them, and then modifies it on request.

\subsection{Observations}
\label{sec:observations}

Keeping the scene's semantics in plain text ensures almost no requirements are placed on the model beyond tool calling, and responses arrive quickly enough for the application to be highly responsive. Redacting the view context from older messages keeps token use minimal and, in our experience, prevents smaller models from being confused by accumulated and partially stale scene information. Even small and inexpensive models, such as \texttt{gemini-2.5-flash-lite} or a local Gemma\cite{gemma2026_gemma4}, delivered a usable experience with near-instant responses. Together with the per-entity rendering scheme of Section~\ref{sec:rendering}, which keeps both frame rate and modification latency essentially unaffected, the complete system, rendering and inference alike, runs responsively on a single workstation with an Intel i9-14900 CPU and an NVIDIA RTX 4090 GPU.

We did, however, also encounter a number of limitations.

Firstly, while the dynamic view context acts as a powerful shortcut, it falters in dense scenes where the view frustum reaches only a short distance, so comparatively little of the surroundings is described. The focused entity likewise depends on the target being near the center of the screen, and inaccuracies in the collider scaffold can cause a neighbouring entity to be reported instead. \texttt{SEARCH\_SCENE} and \texttt{LOOKS\_LIKE} widen this window, but they remain limited ways of exploring a scene.

Secondly, a poor segmentation impacts everything downstream. With our pipeline, granularity can be inconsistent, sometimes isolating individual buildings and sometimes an entire block, and buildings are occasionally missed altogether. This was most pronounced in the Semarang scene, where buildings are dense and directly adjacent.

Thirdly, where the splat is sparse or poorly resolved, the generated description degrades with it, and isolating an entity for capture deprives the vision-language model of the surroundings it would need to judge relative size. More fundamentally, each entity is compressed once, offline, into natural language, so any information not captured at that stage is effectively lost for subsequent reasoning.

Fourthly, the flat entity index and the compact toolset together bound the complexity of what can be resolved. It has no representation of the relationships between entities, which makes queries anchored to a point of reference other than the user difficult, if not impossible. The modification tools are correspondingly primitive. Below, we provide a non-exhaustive list of sample requests the system cannot satisfy:

\begin{itemize}
  \item \textit{``Of those two orange buildings, select the one with a car parked in front.''}
  \item \textit{``Down this street and to the left, past the football field, there's a yellow house. Mark it.''}
  \item \textit{``Change this building's roof from slanted to flat.''} 
  \item \textit{``Hide all the red parts of this building.''}
\end{itemize}

Finally, the validation offered here is qualitative. We report what the system does on a small number of scenes rather than measuring how often it is correct, and a quantitative benchmark of grounding accuracy remains to be constructed.

\section{CONCLUSIONS AND FUTURE WORK}

\subsection{Conclusions}

Large language models have become a popular means of providing an intuitive interface to complex software. 
While their capabilities with text and images are impressive, their ability to reason over and act on three-dimensional representations of the world is still limited. 
With this paper we have begun to bridge that gap, presenting a scope-limited system that renders a 3D scene queryable and interactable through a structured, searchable index of the environment and a compact view of the immediately relevant.

Our testing shows considerable promise for the approach. The modular, backend-agnostic design ensures that the system can adopt the newest and most capable models as they appear, and thus continue to improve without structural change. Meanwhile, the decision to keep scene semantics in plain text limits capabilities, but keeps it reliable and cheap even with the smaller models that can be run locally.

\subsection{Future Work}

Moving from the present system toward more general language understanding and spatial awareness in 3D scenes offers several avenues.

Rather than a purely automatic segmentation, drawing on a map service such as OpenStreetMap\cite{osm} could supply addresses, entity kinds, and street names that no amount of visual inspection can recover, as well as allow for a hierarchy more semantically meaningful than our present flat index.

In addition, the agent's reach and capabilities need to be widened, either by enlarging the toolset (in particular with vision)  or, more radically, by dispensing with a fixed toolset altogether and permitting the agent to act on the scene by executing code through a runtime interpreter.

Finally, the modification tools could be developed considerably further. Bringing them closer to the generative editing of systems such as GaussianEditor\cite{chen2024_gaussianeditor}. Combined with simpler additions such as drawing arrows and annotations directly into the scene, this could elevate the system from a query interface toward a fully fledged situational-awareness assistant.


\bibliography{report} 
\bibliographystyle{spiebib} 

\end{document}